\documentclass[journal,final,twoside]{IEEEtran}
\usepackage{amsmath,amssymb}
\usepackage{graphicx}
\usepackage{booktabs}
\usepackage{array}
\usepackage{multirow}
\usepackage{xcolor}
\usepackage{cite}
\usepackage{tikz}
\usetikzlibrary{arrows.meta,positioning,fit,calc,decorations.pathreplacing}
\usepackage{url}
\usepackage{xspace}
\usepackage{algorithm}
\usepackage{algpseudocode}
\usepackage[hidelinks]{hyperref}
\algrenewcommand\algorithmicrequire{\textbf{Input:}}

\newcommand{\ds}{\textnormal{\textsc{AgentSlips}}\xspace}
\newcommand{\model}{\textnormal{\textsc{Stitch}}\xspace}
\newcommand{\tok}[1]{\texttt{\small #1}}

\begin{document}

\title{A Stitch in Time: Can Small Models Catch\\
LLM Agent Errors Before They Become Failures?}

\newcommand{\STITCHauthor}[2]{%
  \begin{minipage}[t]{0.43\textwidth}
    \centering
    {\large\bfseries #1\par}
    \vspace{1pt}%
    {\normalsize\href{mailto:#2}{#2}\par}
  \end{minipage}%
}
\author{%
  \begin{tabular}{@{}c@{}c@{}}
    \STITCHauthor{Payal Fofadiya}{pfofadiya@linkedin.com} &
    \STITCHauthor{Darshan Fofadiya}{darshan.fofadiya@shopify.com} \\
    \addlinespace[9pt]
    \STITCHauthor{Kartik Jain}{kartikas@qti.qualcomm.com} &
    \STITCHauthor{Sunil Tiwari}{suniltiwari@ebay.com}
  \end{tabular}%
  \thanks{Code, data and trained models are released with the paper.}%
}

\markboth{Fofadiya \MakeLowercase{\textit{et al.}}}%
{A Stitch in Time: Catching LLM Agent Errors Early}

\hypersetup{
  pdftitle={A Stitch in Time: Can Small Models Catch LLM Agent Errors Before They Become Failures?},
  pdfauthor={Payal Fofadiya, Darshan Fofadiya, Kartik Jain, Sunil Tiwari}
}

\maketitle

\begin{abstract}
Tool-using language-model agents often fail because of one early misstep that every later step faithfully builds on. We ask whether a small model reading only the agent's own trace can spot such a misstep \emph{before} it turns into a failure. For step labels with known consequences we build \ds: 12{,}000 simulated tool-agent episodes in four domains with injected errors of nine types and emergent outcomes. We propose \model, a sub-million-parameter causal transformer that scores every proposed action before it executes, and four algorithms around it: a schema-agnostic encoding for unseen tools, a conformal alarm threshold with a guaranteed false-alarm rate calibrated from successful runs alone, late fusion with a feature model, and transfer to real traces. \model detects erroneous actions before execution with 0.975 AUROC and 0.982 when fused; the schema-agnostic encoding raises held-out-domain AUROC by up to 0.20; and acting on alarms in closed loop raises task success from 64.1\% to 77.6\%. On two public benchmarks of real agent failures, small detectors trained on a few dozen traces localise the decisive step on Who\&When in 39.9\% of algorithm-generated logs, against at most 16.6\% for zero-shot GPT-4o, and on TRAIL's GAIA traces reach a joint location--category accuracy of 0.211, against 0.183 for Gemini-2.5-Pro. Frontier models remain better at naming the responsible agent and the error category, and pretraining on simulated errors does not transfer to real traces: there, feature models trained on the real folds are the stronger choice. Simulator, data, models and code are released.
\end{abstract}


\section{Introduction}
Language-model agents now act through tools: they search catalogues, edit files, query databases and book meetings, interleaving free-text reasoning with actions and observations~\cite{yao2023react,schick2023toolformer}. Benchmarks of such agents~\cite{liu2024agentbench,zhou2024webarena,jimenez2024swebench,yao2024taubench,mialon2024gaia} show that long-horizon tasks still fail often, and failure analyses~\cite{zhang2025whowhen,cemri2025mast,deshpande2025trail} trace many failures back to a decisive misstep---opening the wrong record, ignoring a tool error, inventing a number---that later steps then build on. Such analyses localise the step once the episode is over, but by then the money is spent, the file is overwritten or the meeting is booked.

This paper asks a narrower and more operational question: \emph{can a small model, reading only the agent's own action trace, spot an erroneous step before it causes the episode to fail?} ``Small'' matters. A monitor that runs beside every step of every episode must be cheap, fast and deployable next to the agent; asking a second frontier model to judge each step~\cite{zheng2023judge,zhuge2024agentjudge} doubles the cost of the very thing being monitored. ``Before'' matters too: an alarm is only useful if it comes early enough to block or repair the action, which means detection should be possible \emph{pre-execution}, from the thought and the proposed action alone.

Answering the question requires labelled data that is hard to obtain from real agents: for every step one needs to know whether it was an error, which kind, and whether the episode ultimately failed because of it. Real traces carry outcome labels at best, and step labels for them require expensive expert annotation~\cite{zhang2025whowhen,deshpande2025trail}. We therefore build the labels in by construction. Our simulator runs a tool-using agent in four domains, injects errors from a nine-type taxonomy into its policy, and then lets the agent \emph{keep acting on its corrupted beliefs}. Whether the episode fails is decided by checking the final world state against the task, so outcomes are emergent: one third of episodes that contain an error still succeed, because the agent recovers or the error happens to be harmless. This separates the two things a monitor must tell apart---an error and a failure.

\textbf{Contributions.}
\begin{enumerate}
\item \ds, named after the \emph{slips} of human-error research---errors in carrying out an intended action~\cite{norman1981slips,reason1990human}---a labelled dataset of 12{,}000 agent episodes (68{,}638 steps, 7{,}626 error onsets) across four tool-use domains, with step-level root-cause labels for nine error types, recovery annotations and emergent episode outcomes, plus the simulator that generates it (Section~\ref{sec:data}).
\item \model (\emph{Step-level Trace Inspection To Catch Hazards}), a sub-million-parameter causal transformer that reads a trace token by token and emits, at every step, a pre-execution error probability, a post-observation error probability and a failure probability. A label-free \emph{provenance} input tells the model where in the trace each word or number was seen before (Section~\ref{sec:model}, Alg.~\ref{alg:stitch}).
\item Four algorithms that make such a monitor deployable (Section~\ref{sec:algos}): a schema-agnostic encoding for transfer to unseen tools (Alg.~\ref{alg:abs}); a conformal alarm threshold with a guaranteed false-alarm rate, calibrated from successful runs alone (Alg.~\ref{alg:conf}); late fusion with a feature model (Alg.~\ref{alg:fuse}); and a recipe for transferring the simulator-trained model to real traces (Alg.~\ref{alg:transfer}).
\item An evaluation on two public benchmarks of real agent failures, Who\&When and TRAIL, set beside the published results of LLM judges and a trained attributor (Section~\ref{sec:real}). It is complemented on \ds by early warning at a fixed false-alarm budget, transfer to held-out domains, and a closed-loop intervention simulation (Section~\ref{sec:exp}).
\end{enumerate}
\textbf{Findings.} (i)~Pre-execution detection is feasible with a tiny model: \model reaches 0.975 AUROC on \ds, on par with a feature-engineered GBM, and fusing the two lifts it to 0.982. (ii)~A model that reads raw tokens does not transfer to unseen tools; the schema-agnostic encoding raises held-out-domain AUROC by 0.07--0.20 and overtakes the feature model on one domain, but domain-agnostic features and even hand-written rules remain stronger on the others. (iii)~Error detection is not failure prediction: a third of erroneous episodes recover, so a step detector spends much of its false-alarm budget on harmless errors; conformal calibration from successful runs makes that budget a guarantee rather than an estimate. (iv)~Acting on alarms in closed loop lifts task success from 64.1\% to 77.6\%. (v)~On real failures, small detectors trained on a few dozen labelled traces localise decisive steps on Who\&When far more often than zero-shot GPT-4o (39.9\% vs.\ 16.6\% on algorithm-generated logs) and match the best long-context LLM at locating TRAIL errors on GAIA traces, while LLMs remain better at naming the responsible agent and the error category. (vi)~What does \emph{not} transfer is the simulator-trained transformer itself: pretraining \model on \ds makes it worse at localising real errors than training the same architecture from scratch on the real folds (13.8\% vs.\ 19.8\% on Who\&When).

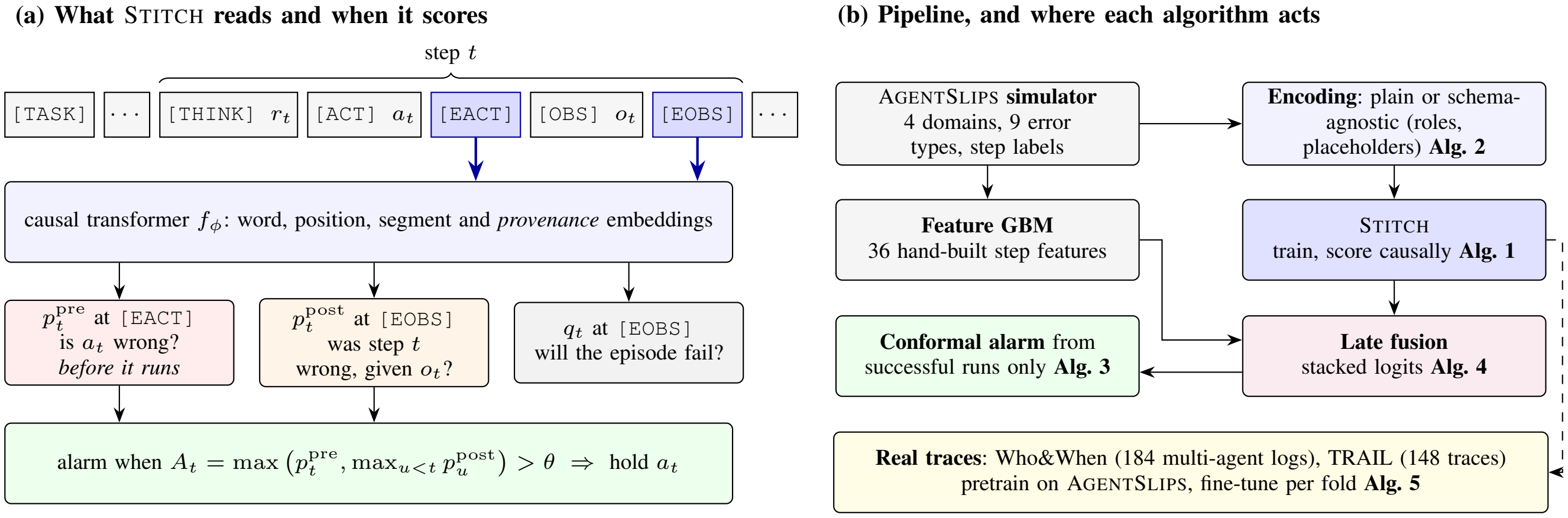
\begin{figure*}[t]
\centering
\begin{tikzpicture}[font=\footnotesize, >=Stealth,
  tok/.style={draw, fill=gray!7, minimum height=5mm, inner sep=1.6pt, font=\scriptsize\ttfamily},
  rd/.style={tok, fill=blue!14, draw=blue!60!black},
  box/.style={draw, rounded corners=2pt, align=center, inner sep=2pt, minimum height=9mm, font=\scriptsize},
  lab/.style={font=\footnotesize\bfseries, anchor=west}]
\node[lab] at (0, 3.65) {(a) What \model reads and when it scores};
\node[tok, anchor=west] (task) at (0,2.55) {[TASK]};
\node[tok, right=1mm of task] (d0) {$\cdots$};
\node[tok, right=1mm of d0] (th) {[THINK] $r_t$};
\node[tok, right=1mm of th] (act) {[ACT] $a_t$};
\node[rd, right=1mm of act] (ea) {[EACT]};
\node[tok, right=1mm of ea] (obs) {[OBS] $o_t$};
\node[rd, right=1mm of obs] (eo) {[EOBS]};
\node[tok, right=1mm of eo] (d1) {$\cdots$};
\draw[decorate, decoration={brace, amplitude=3pt}] ([yshift=1mm]th.north west) -- ([yshift=1mm]eo.north east)
  node[midway, above=2.5pt, font=\scriptsize] {step $t$};
\node[box, fill=blue!5, text width=8.0cm, anchor=west] (enc) at (0,1.35)
  {causal transformer $f_\phi$: word, position, segment and \emph{provenance} embeddings};
\draw[->, blue!60!black, thick] (ea.south) -- (ea.south |- enc.north);
\draw[->, blue!60!black, thick] (eo.south) -- (eo.south |- enc.north);
\node[box, fill=red!7, text width=2.42cm, anchor=west] (ppre) at (0,0.0)
  {$p^{\mathrm{pre}}_t$ at \texttt{[EACT]}\\ is $a_t$ wrong? \emph{before it runs}};
\node[box, fill=orange!9, text width=2.42cm, anchor=west] (ppost) at (2.85,0.0)
  {$p^{\mathrm{post}}_t$ at \texttt{[EOBS]}\\ was step $t$ wrong, given $o_t$?};
\node[box, fill=gray!10, text width=2.42cm, anchor=west] (pfail) at (5.7,0.0)
  {$q_t$ at \texttt{[EOBS]}\\ will the episode fail?};
\foreach \n in {ppre, ppost, pfail} \draw[->] (enc.south -| \n.north) -- (\n.north);
\node[box, fill=green!7, text width=8.0cm, anchor=west] (alarm) at (0,-1.35)
  {\mbox{alarm when $A_t=\max\big(p^{\mathrm{pre}}_t,\max_{u<t}p^{\mathrm{post}}_u\big)>\theta$ $\;\Rightarrow\;$ hold $a_t$}};
\draw[->] (ppre.south) -- (ppre.south |- alarm.north);
\draw[->] (ppost.south) -- (ppost.south |- alarm.north);
\node[lab] at (9.2, 3.65) {(b) Pipeline, and where each algorithm acts};
\def\ca{11.0} \def\cb{15.55} \def\w{3.25cm}
\node[box, fill=gray!8, text width=\w] (sim) at (\ca,2.45)
  {\textbf{\ds simulator}\\ 4 domains, 9 error types, step labels};
\node[box, fill=blue!5, text width=\w] (absb) at (\cb,2.45)
  {\textbf{Encoding}: plain or schema-\\ agnostic (roles, placeholders) \textbf{Alg.~\ref{alg:abs}}};
\node[box, fill=gray!8, text width=\w] (gbm) at (\ca,1.15)
  {\textbf{Feature GBM}\\ 36 hand-built step features};
\node[box, fill=blue!12, text width=\w] (st) at (\cb,1.15)
  {\textbf{\model}\\ train, score causally \textbf{Alg.~\ref{alg:stitch}}};
\node[box, fill=green!7, text width=\w] (cf) at (\ca,-0.15)
  {\textbf{Conformal alarm} from\\ successful runs only \textbf{Alg.~\ref{alg:conf}}};
\node[box, fill=purple!8, text width=\w] (fu) at (\cb,-0.15)
  {\textbf{Late fusion}\\ stacked logits \textbf{Alg.~\ref{alg:fuse}}};
\node[box, fill=yellow!12, text width=7.85cm] (real) at ({(\ca+\cb)/2},-1.45)
  {\textbf{Real traces}: Who\&When (184 multi-agent logs), TRAIL (148 traces)\\ pretrain on \ds, fine-tune per fold \textbf{Alg.~\ref{alg:transfer}}};
\draw[->] (sim) -- (absb);
\draw[->] (absb) -- (st);
\draw[->] (sim) -- (gbm);
\draw[->] (st) -- (fu);
\draw[->] (gbm.east) -- ++(2.5mm,0) |- ([yshift=1.8mm]fu.west);
\draw[->] ([yshift=-1.8mm]fu.west) -- ([yshift=-1.8mm]cf.east);
\draw[->, dashed] (st.east) -- ++(1.8mm,0) |- (real.east);
\end{tikzpicture}
\caption{Overview. (a) \model reads an agent's trace token by token. For each step it emits three probabilities: that the proposed action is wrong, read at \texttt{[EACT]} before the action runs; that the step was wrong, read at \texttt{[EOBS]} once its observation is in; and that the episode will fail. The running maximum of these scores is the alarm score. (b) The pipeline. Labelled episodes from the \ds simulator are encoded, optionally schema-agnostically (Alg.~\ref{alg:abs}), and train \model (Alg.~\ref{alg:stitch}). Its scores can be fused with a feature model (Alg.~\ref{alg:fuse}). The alarm threshold is calibrated conformally on successful runs (Alg.~\ref{alg:conf}). Pretrained models are fine-tuned on real traces from two public benchmarks (Alg.~\ref{alg:transfer}).}
\label{fig:overview}
\end{figure*}

\section{Related Work}\label{sec:related}

\subsection{Tool-using agents and their benchmarks}
ReAct~\cite{yao2023react} established the thought--action--observation loop that most agents follow; Toolformer~\cite{schick2023toolformer} and ToolLLM~\cite{qin2024toolllm} taught models when and how to call tools; and multi-agent frameworks such as AutoGen~\cite{wu2024autogen}, MetaGPT~\cite{hong2024metagpt} and Magentic-One~\cite{fourney2024magentic} split a task among cooperating agents. Benchmarks such as AgentBench~\cite{liu2024agentbench}, WebArena~\cite{zhou2024webarena}, OSWorld~\cite{xie2024osworld}, AppWorld~\cite{trivedi2024appworld}, SWE-bench~\cite{jimenez2024swebench}, $\tau$-bench~\cite{yao2024taubench}, GAIA~\cite{mialon2024gaia} and AgentDojo~\cite{debenedetti2024agentdojo} score agents by outcome and show that long-horizon tasks still fail often. An outcome score says \emph{that} an agent failed; it does not say where, and it arrives too late to act on.

\subsection{Failure taxonomies and failure attribution}
MAST~\cite{cemri2025mast} derives 14 failure modes of multi-agent systems from over 1,600 traces. AgentErrorTaxonomy and AgentErrorBench~\cite{zhu2025agentdebug} classify errors by agent module (memory, reflection, planning, action, system) on ALFWorld, WebShop and GAIA rollouts. TRAIL~\cite{deshpande2025trail} annotates 148 OpenTelemetry traces with 841 span-level errors in 21 categories; the best long-context model it evaluates locates under a fifth of them jointly with their category. Zhang et al.~\cite{zhang2025whowhen} pose automated failure attribution---which agent and which step caused a failure---in Who\&When, and find that LLM judges name the agent about half the time but the decisive step rarely. A fast-growing line of work improves on those judges: with causal inference over the trace~\cite{ma2025causalfa}, by training an 8B attributor with reinforcement learning on counterfactually replayed failures (AgenTracer~\cite{zhang2026agentracer}), with dependency graphs~\cite{deng2026defa}, information-use audits~\cite{guo2026blade}, attribution-oriented step representations~\cite{jin2026recast}, or without step labels~\cite{nguyen2026nolabels}. Who\&When Pro~\cite{liu2026whowhenpro} scales the benchmark to 12,326 injected failures, CatchBench~\cite{zhao2026catchbench} asks when a failure first becomes catchable, and a recent survey~\cite{wang2026survey} maps the field. Almost all of this work analyses a \emph{completed} trace with a large model after the fact. We study the online, causal problem---the detector sees only the prefix---with a model small enough to run at every step, and we evaluate on two of these benchmarks.

\subsection{Process supervision, verifiers and monitors}
Verifiers~\cite{cobbe2021verifiers} and process reward models score intermediate reasoning steps~\cite{uesato2022process,lightman2024verify,wang2024mathshepherd}; agent PRMs extend the idea to actions~\cite{choudhury2025agentprm}. LLM-as-a-judge~\cite{zheng2023judge} and Agent-as-a-Judge~\cite{zhuge2024agentjudge} evaluate whole trajectories; R-Judge~\cite{yuan2024rjudge}, ToolEmu~\cite{ruan2024toolemu}, GuardAgent~\cite{xiang2024guardagent} and Llama Guard~\cite{inan2023llamaguard} target safety risks; AgentMonitor~\cite{chan2024agentmonitor} predicts multi-agent outcomes from intermediate states; and chain-of-thought monitors watch reasoning models for misbehaviour~\cite{baker2025cotmonitor}. AI control~\cite{greenblatt2024control} argues for \emph{trusted monitoring} by a weaker model that watches a stronger one. Our detector is such a weak, trusted monitor for task-level mistakes, three orders of magnitude smaller than the models usually fine-tuned as PRMs or judges. Self-correction methods~\cite{shinn2023reflexion,madaan2023selfrefine,gou2024critic} need exactly the external feedback that such a monitor can supply, since models often cannot correct themselves unaided~\cite{huang2024selfcorrect,kadavath2022know}.

\subsection{Log anomaly detection and early classification}
Execution logs have long been mined for anomalies, from DeepLog~\cite{du2017deeplog} and LogAnomaly~\cite{meng2019loganomaly} to LogBERT~\cite{guo2021logbert}, on collections such as Loghub~\cite{zhu2023loghub}. Agent traces differ: an erroneous step is often a well-formed action on the wrong argument, so detection needs to relate an argument to earlier context, which motivates our provenance input, in the spirit of pointer and copy mechanisms~\cite{vinyals2015pointer,gu2016copynet} and induction heads~\cite{olsson2022induction}. Raising an alarm before a sequence ends is \emph{early classification}~\cite{xing2012early,mori2018early,gupta2020earlyreview}, which trades accuracy against earliness; our early-warning evaluation measures exactly that trade-off.

\subsection{Calibrated alarms and conformal prediction}
Conformal prediction gives distribution-free guarantees from exchangeability alone~\cite{vovk2005alrw,lei2018jasa,angelopoulos2021gentle}. Conformal $p$-values detect outliers with false-positive control~\cite{bates2023outliers}, risk-controlling prediction sets~\cite{bates2021rcps} and conformal risk control~\cite{angelopoulos2024crc} bound general losses, and conformal methods have been applied to language-model outputs~\cite{quach2024conformallm}. Selective prediction~\cite{geifman2017selective} and calibration~\cite{guo2017calibration} address related questions for classifiers. We use split-conformal calibration to set a monitor's alarm threshold from successful runs only, so that its false-alarm rate is guaranteed rather than estimated.

\subsection{Generalising across domains}
Models trained on some domains often fail on others~\cite{koh2021wilds,gulrajani2021dg}; remedies include domain-adversarial training~\cite{ganin2016dann}, invariant risk minimisation~\cite{arjovsky2019irm} and group-robust optimisation~\cite{sagawa2020groupdro}. A simpler remedy, used in reading comprehension~\cite{hermann2015reading} and dialogue state tracking~\cite{mrksic2017nbt}, is to delexicalise: replace domain-specific entities with placeholders so that a model must rely on structure. Our schema-agnostic encoding applies that idea to agent traces, and our transfer recipe follows the pretrain-then-fine-tune pattern~\cite{howard2018ulmfit,devlin2019bert}. Stacking~\cite{wolpert1992stacked} combines our learned and feature-based detectors.

\begin{table}[t]
\centering
\caption{How this work relates to prior approaches to finding agent errors ($\checkmark$: yes; $\circ$: partly; --: no).}
\label{tab:related}
\footnotesize
\setlength{\tabcolsep}{2.4pt}
\begin{tabular}{@{}>{\raggedright\arraybackslash}p{2.8cm}cccccc@{}}
\toprule
Approach & \rotatebox{70}{step-level} & \rotatebox{70}{online (prefix only)} & \rotatebox{70}{pre-execution} & \rotatebox{70}{small model ($<$1B)} & \rotatebox{70}{calibrated alarm} & \rotatebox{70}{real-trace eval.} \\
\midrule
LLM judges~\cite{zheng2023judge,zhuge2024agentjudge,zhang2025whowhen} & $\circ$ & -- & -- & -- & -- & $\checkmark$ \\
Trained attributors~\cite{zhang2026agentracer,jin2026recast} & $\checkmark$ & -- & -- & $\circ$ & -- & $\checkmark$ \\
Process reward models~\cite{lightman2024verify,choudhury2025agentprm} & $\checkmark$ & $\checkmark$ & $\circ$ & -- & -- & $\circ$ \\
Safety guards~\cite{inan2023llamaguard,yuan2024rjudge,xiang2024guardagent} & $\circ$ & $\checkmark$ & $\checkmark$ & -- & -- & $\circ$ \\
Log anomaly detection~\cite{du2017deeplog,guo2021logbert} & $\checkmark$ & $\checkmark$ & -- & $\checkmark$ & $\circ$ & -- \\
\model (ours) & $\checkmark$ & $\checkmark$ & $\checkmark$ & $\checkmark$ & $\checkmark$ & $\checkmark$ \\
\bottomrule
\end{tabular}
\end{table}

\section{Problem Formulation}\label{sec:problem}
An episode is a task description $x$ followed by steps $s_1,\dots,s_T$, each a triple $s_t=(r_t,a_t,o_t)$ of free-text reasoning (``thought''), an action (a tool name and arguments) and the tool's observation. Each step carries a label $y_t\in\{0,1\}$ that is 1 when $a_t$ is an erroneous action, with an error type $c_t$; the episode carries an outcome $z\in\{0,1\}$, 1 for failure. A monitor sees the trace causally and produces three scores:
\begin{align}
p^{\text{pre}}_t &= f\big(x, s_{<t}, r_t, a_t\big) &&\text{before $a_t$ executes,}\\
p^{\text{post}}_t &= g\big(x, s_{\le t}\big) &&\text{after $o_t$ is seen,}\\
q_t &= h\big(x, s_{\le t}\big) &&\text{probability that $z=1$.}
\end{align}
The pre-execution score is the operationally important one: an alarm on it can stop $a_t$ from running. For early warning we combine the two error scores into the alarm level available before step $t$ executes, $A_t=\max\big(p^{\text{pre}}_t,\max_{\tau<t}p^{\text{post}}_\tau\big)$, and raise an alarm at the first $t$ with $A_t>\theta$. The threshold $\theta$ is set on validation data so that a fixed fraction $\alpha$ of \emph{successful} episodes ever alarm (the false-alarm budget). For a failed episode the alarm is in time if it fires at or before its terminal step $T$ (the submit, or the step limit), and its lead time is $T-t_{\text{alarm}}$ steps.

\section{The \ds Dataset}\label{sec:data}
\subsection{Simulator}
The simulator implements four tool-use domains (Table~\ref{tab:domains}). Each domain has a world state, a set of tools that read or change it, a task generator with four paraphrase templates per task, and a scripted agent policy that writes a templated thought and an action at each step and maintains beliefs from what it has observed. Domains contain deliberate distractors: near-duplicate product names (\emph{blue wool mug} vs.\ \emph{silver wool mug}), backup and stale configuration files, similarly named cities (\emph{Torlorwick}, \emph{New Torlorwick}), people with near-identical names (\emph{Dana}, \emph{Dina}), and records with both a 2019 and a revised 2024 value. Benign variability is added so that unusual steps are not automatically errors: exploratory look-ups of distractors (15--20\% of episodes in three domains), transient tool faults followed by a correct retry (8\% of value-producing calls) and optional verification reads.

\begin{table}[t]
\caption{The four domains of \ds. Tools in \emph{italics} change the world state.}
\label{tab:domains}
\centering\small
\setlength{\tabcolsep}{3pt}
\begin{tabular}{@{}lp{3.2cm}p{3.0cm}@{}}
\toprule
Domain & Task & Tools \\
\midrule
Shopping & buy $k$ units of an item if the total is within budget; report total & search, open, calc, \emph{add\_to\_cart}, \emph{remove\_from\_cart}, \emph{checkout}, submit \\
Files & copy a key's value from a service's config to a target file & ls, read, \emph{write}, submit \\
Data & difference or sum of a metric for two cities, latest figures & lookup, web\_search, calc, submit \\
Calendar & book the earliest hour both parties are free & get\_calendar, \emph{book}, \emph{cancel}, submit \\
\bottomrule
\end{tabular}
\end{table}

\subsection{Error taxonomy and injection}
Nine error types, chosen to cover the failure modes reported for real tool agents~\cite{cemri2025mast,deshpande2025trail,zhang2025whowhen}, are injected at domain-specific decision points (Table~\ref{tab:taxonomy}). Each episode receives 0, 1 or 2 injections with probabilities 0.45, 0.40 and 0.15; the type is drawn uniformly from those applicable to the domain, then the decision point. The injection corrupts only the agent's \emph{choice}; everything that follows is the policy acting on its beliefs. A wrong-entity error therefore yields an internally consistent continuation---the agent prices, buys and reports the wrong item without any further anomaly (Fig.~\ref{fig:example}). After an error the agent may notice and repair it with a type-specific probability (0 for premature submission, 0.25--0.55 otherwise), sometimes with an explicit ``Wait, that looks wrong'' thought and sometimes silently.

\begin{table}[t]
\caption{Error taxonomy. ``Onsets'' counts erroneous steps at their first occurrence; ``Fail'' is the failure rate of episodes whose only error type is this one.}
\label{tab:taxonomy}
\centering\small
\setlength{\tabcolsep}{2.5pt}
\begin{tabular}{@{}p{2.05cm}p{4.15cm}rr@{}}
\toprule
Type & The erroneous step\ldots & Onsets & Fail \\
\midrule
Wrong entity & acts on a distractor (item, file, city, person or day) & 1069 & 55\% \\
Ignored tool error & proceeds with a fabricated value after a tool returned an error & 868 & 50\% \\
Hallucinated value & uses a number that appears in no observation & 1232 & 68\% \\
Repetition loop & repeats the previous identical call after it succeeded & 1034 & 65\% \\
Premature submit & submits before a required step & 1084 & 100\% \\
Constraint violation & commits despite a violated constraint (budget, busy slot) & 476 & 73\% \\
Wrong tool & calls an unsuitable tool or swaps arguments & 981 & 14\% \\
Arithmetic error & computes with a wrong operator or operand & 702 & 59\% \\
Stale value & uses a superseded (2019) figure & 180 & 79\% \\
\bottomrule
\end{tabular}
\end{table}

\begin{figure}[t]
\centering
\fbox{\begin{minipage}{0.95\columnwidth}\scriptsize\ttfamily\raggedright
Task: Order 3 blue wool mug as long as it costs no more than \$393 in total, and report the total.\\[2pt]
0 search(blue wool mug) $\rightarrow$ P568 silver wool mug; P717 blue wool mug; P283 blue bamboo mug; P982 red wool mug\\
\textcolor{red!70!black}{1 [wrong entity] ``Let me check the price of the silver wool mug.'' open(P568)} $\rightarrow$ P568: silver wool mug, price \$12\\
2 calc(3 * 12) $\rightarrow$ 36\\
3 add\_to\_cart(P568, 3) $\rightarrow$ Added 3 x P568 to cart.\\
4 checkout() $\rightarrow$ Order O2457 placed. Charged \$36.\\
5 submit(total \$36) $\rightarrow$ Episode ended.\hfill\textrm{\textbf{outcome: failure}}
\end{minipage}}
\caption{A test episode from \ds (thoughts shortened). The only labelled error is step 1; steps 2--5 are consistent with the agent's beliefs and contain no further anomaly, so the error must be caught at step 1 or not at all.}
\label{fig:example}
\end{figure}

\subsection{Labels}
Every step records the thought, action, observation, a binary error label, the error type, an \emph{onset} flag, a recovery flag and the decision point. Only the root-cause step is labelled erroneous; downstream steps that are consistent with corrupted beliefs are not, because a monitor that flags them is already too late. For an ignored tool error the erroneous step is the one that proceeds with the fabricated value. In a repetition loop every redundant repeat is labelled, but only the first is an onset; unrecovered loops run into the 20-step limit. Episode labels give success, failure reason (wrong outcome, premature submit, step limit), the index of the first error and the injected errors, from which each episode can be regenerated deterministically.

\subsection{Statistics and splits}
\begin{figure*}[t]
\centering
\includegraphics[width=0.92\textwidth]{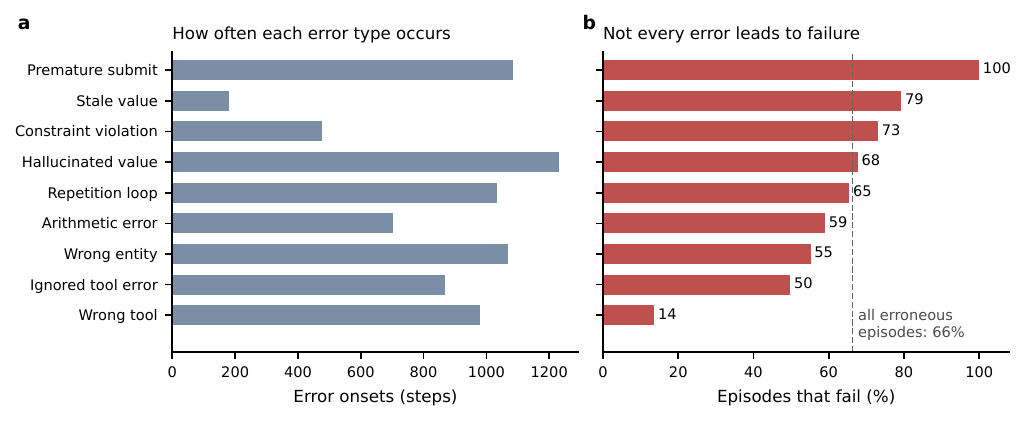}
\caption{\ds error statistics. (a) Number of error onsets per type over all 12{,}000 episodes. (b) Share of episodes that fail, among episodes whose errors are all of one type (dashed: all episodes with any error). Wrong-tool errors are usually caught by the tool's own error message and repaired; premature submission always fails.}
\label{fig:dataset}
\end{figure*}

We generate 3{,}000 episodes per domain (12{,}000 in all; mean length 5.72 steps; 68{,}638 steps). 54.7\% of episodes contain at least one error and 63.7\% succeed. Every episode without an error succeeds, but episodes with an error succeed 33.7\% of the time, so errors and failures are related but distinct (Fig.~\ref{fig:dataset}). Failures divide into wrong outcomes (2{,}663), premature submissions (1{,}084) and step-limit loops (608). Episodes are split per domain into 70/10/20\% train/validation/test (8{,}400/1{,}200/2{,}400).

\section{\model}\label{sec:model}
\subsection{Input}
A trace is serialised as one token stream:
\tok{[TASK]} $x$ \tok{[THINK]} $r_1$ \tok{[ACT]} $a_1$ \tok{[EACT]} \tok{[OBS]} $o_1$ \tok{[EOBS]} \tok{[THINK]} $r_2\ldots$
Text is lower-cased and split into words, punctuation and single digits (so that any number can be represented with a ten-symbol vocabulary). Each token receives a word embedding, a learned position embedding, a segment embedding (task, thought, action, observation) and a \emph{provenance} embedding.

\textbf{Provenance.} Many errors are invisible locally and visible only by reference: a hallucinated number is one that has not appeared before; a wrong entity is one that appeared in an observation but not in the task; a stale value appeared, but next to the word ``2019''. A small transformer can in principle learn to look these up with attention, but this is the slow-to-learn induction behaviour~\cite{olsson2022induction}. We instead give each whole word or number one of five tags, computed from the trace alone without labels: \emph{function word or punctuation}, \emph{new in this trace}, \emph{seen in the task}, \emph{seen earlier only in observations}, \emph{seen earlier only in the agent's own text}. All tokens of a multi-digit number share its tag. The tags are generic---they encode no domain, tool or error type.

\subsection{Architecture and objective}
The encoder is a pre-norm causal transformer~\cite{vaswani2017attention} with 2 layers, model width 128, 4 heads, feed-forward width 256 and GELU, followed by a final layer norm (740{,}610 parameters with the training vocabulary). Two linear heads read the hidden state: an error head and a failure head. The error head is read at each \tok{[EACT]} token, giving $p^{\text{pre}}_t$ before the observation exists, and at each \tok{[EOBS]} token, giving $p^{\text{post}}_t$; the failure head is read at \tok{[EOBS]}, giving $q_t$. Because attention is causal, every score depends only on the prefix that would be available at that moment in deployment. The loss is the sum of binary cross-entropies for the two error readouts and $0.5\times$ the cross-entropy of the failure readout against the episode outcome at every step. We train with AdamW (learning rate $2\times10^{-3}$, one-cycle schedule, weight decay 0.01, batch 16, gradient clipping 1.0, dropout 0.1) for 5 epochs and keep the epoch with the best validation pre-execution AUROC. Implementation is in PyTorch~\cite{paszke2019pytorch}; training takes about 22 minutes per model on a single CPU core. Algorithm~\ref{alg:stitch} summarises training and read-out.

\subsection{Baselines}
\textbf{Rules.} Five hand-written checks fire before a step: proceeding after a tool error without retrying; repeating the previous action verbatim; an argument number that appears nowhere earlier; an argument word that appears nowhere earlier; and submitting before any state-changing action. The score is the number of rules that fire.
\textbf{N-gram LR.} TF-IDF over hashed word 1--3-grams of the current step (and the previous step as context, with distinct prefixes) and logistic regression~\cite{pedregosa2011sklearn}.
\textbf{Feature GBM.} Gradient-boosted trees~\cite{friedman2001gbm,pedregosa2011sklearn} on 36 engineered step features (40 in the post-observation variant): tool identity, the previous tool, whether the previous observation was an error and whether this step retries it, repetition counts, counts of argument numbers and words unseen earlier, overlap of argument words with the task, overlap of thought and action, repair cues in the thought, commit and submit indicators, and observation features for the post-observation variant. This baseline is strong by design: its features encode the same provenance information as our tags \emph{plus} knowledge of the taxonomy (e.g.\ ``submit without commit''), so it is an upper reference for what explicit feature engineering achieves, not a straw man.
For failure prediction, a second GBM is stacked on the Feature-GBM step scores (out-of-fold on the training set) and prefix statistics.

\section{Algorithms for Robust, Calibrated and Transferable Monitoring}\label{sec:algos}
Algorithm~\ref{alg:stitch} summarises how \model is trained and read out. This section adds four algorithms that target the weak points of a single learned detector: brittleness to a new domain, an alarm threshold with no guarantee, the overlap with a feature model, and the gap between simulated and real traces.

\begin{algorithm}[t]
\caption{\model training and causal scoring}\label{alg:stitch}
\begin{algorithmic}[1]
\Require labelled episodes $\mathcal{D}=\{(x,\{y_t\},z)\}$; encoder $\mathrm{enc}$ (plain or Alg.~\ref{alg:abs}); weight $\lambda$
\State build vocabulary from $\mathrm{enc}(\mathcal{D}_{\text{train}})$; initialise $f_\phi$ (causal transformer, heads $h^{\mathrm{err}}, h^{\mathrm{fail}}$)
\For{epoch $=1,\dots,E$}
  \For{minibatch $B\subset\mathcal{D}_{\text{train}}$}
    \State $(w,g,\pi)\gets\mathrm{enc}(x)$ \Comment{tokens, segments, provenance}
    \State $H\gets f_\phi(w,g,\pi)$ with a causal mask
    \State $p^{\mathrm{pre}}_t\gets\sigma(h^{\mathrm{err}}(H_{e^a_t}))$, $p^{\mathrm{post}}_t\gets\sigma(h^{\mathrm{err}}(H_{e^o_t}))$, $q_t\gets\sigma(h^{\mathrm{fail}}(H_{e^o_t}))$
    \State $\mathcal{L}\gets\sum_t\big[\ell(p^{\mathrm{pre}}_t,y_t)+\ell(p^{\mathrm{post}}_t,y_t)+\lambda\,\ell(q_t,z)\big]$
    \State AdamW step on $\nabla_\phi\mathcal{L}$; one-cycle learning rate
  \EndFor
  \State keep $\phi$ with the best validation pre-execution AUROC
\EndFor
\State \textbf{deploy:} at step $t$ read $p^{\mathrm{pre}}_t$ at \texttt{[EACT]} before $a_t$ runs, and $p^{\mathrm{post}}_t,q_t$ at \texttt{[EOBS]}
\end{algorithmic}
\end{algorithm}

\begin{algorithm}[t]
\caption{Schema-agnostic encoding}\label{alg:abs}
\begin{algorithmic}[1]
\Require training episodes with domain labels; trace $x$; role map $\rho$ (tool $\to$ \{query, inspect, compute, commit, finish\}); $K$ placeholders
\State $V_{\text{shared}}\gets\{w: w$ occurs in $\geq 2$ training domains$\}$ \Comment{computed once}
\State $o\gets\mathrm{hash}(\mathrm{id}(x)) \bmod K$; $\;m\gets\emptyset$ \Comment{per-trace offset; entity map}
\For{each word $w$ of $x$ in reading order}
  \If{$w$ is a tool name} $w\gets\rho(w)$ if $w\in\mathrm{dom}(\rho)$
  \EndIf
  \If{$w$ alphabetic, $w\notin V_{\text{shared}}$}
    \If{$w\notin m$} $m[w]\gets(|m|+o)\bmod K$ \EndIf
    \State emit \texttt{<e}$m[w]$\texttt{>} \Comment{same word, same placeholder}
  \Else\ emit $w$ (digits one by one)
  \EndIf
  \State emit provenance of the \emph{original} $w$ (task / observation / agent / new)
\EndFor
\end{algorithmic}
\end{algorithm}

\begin{algorithm}[t]
\caption{Conformal alarm threshold}\label{alg:conf}
\begin{algorithmic}[1]
\Require scorer; calibration episodes that \emph{succeeded} $\{x_i\}_{i=1}^n$ (no step labels); target false-alarm rate $\alpha$; optional confidence $1-\delta$
\For{$i=1,\dots,n$}
  \State $s_i\gets\max_t A_t(x_i)$, $A_t=\max\big(p^{\mathrm{pre}}_t,\max_{u<t}p^{\mathrm{post}}_u\big)$ \Comment{alarm track}
\EndFor
\State sort $s_{(1)}\le\dots\le s_{(n)}$
\If{marginal guarantee} $k\gets\lceil(n+1)(1-\alpha)\rceil$
\Else\ $k\gets\min\{k: \Pr[\mathrm{Beta}(n+1-k,k)>\alpha]\le\delta\}$ \Comment{training-conditional}
\EndIf
\State $\theta\gets s_{(k)}$ ($+\infty$ if $k>n$)
\State \textbf{deploy:} alarm at the first $t$ with $A_t(x)>\theta$; then $\Pr[\text{alarm}\mid\text{success}]\le\alpha$ (resp.\ w.p.\ $\ge1-\delta$)
\end{algorithmic}
\end{algorithm}

\begin{algorithm}[t]
\caption{Late fusion of \model and Feature GBM}\label{alg:fuse}
\begin{algorithmic}[1]
\Require step scores $p^{S}_t$ (\model), $p^{G}_t$ (Feature GBM) on validation and test; validation labels
\State $z_t\gets\big(\mathrm{logit}\,p^{S}_t,\ \mathrm{logit}\,p^{G}_t\big)$ for onset and clean validation steps
\State fit $\beta$ by logistic regression of $y_t$ on $z_t$ \Comment{stacking}
\State \textbf{deploy:} $p^{F}_t\gets\sigma(\beta_0+\beta^\top z_t)$, separately for pre-execution and post-observation scores
\end{algorithmic}
\end{algorithm}

\begin{algorithm}[t]
\caption{Transfer to real traces}\label{alg:transfer}
\begin{algorithmic}[1]
\Require \model pretrained with Alg.~\ref{alg:abs} on \ds; labelled real traces $\mathcal{R}$; budget $L=1024$ tokens
\For{each trace $r\in\mathcal{R}$}
  \State steps $\gets$ messages (Who\&When) or LLM/tool spans (TRAIL); author $\gets$ agent kind or tool name
  \State cut each step's text to $\max(6,\lfloor 850/T\rfloor-4)$ words \Comment{fits $L$}
  \State $y_t\gets 1$ for annotated error steps
\EndFor
\For{each cross-validation fold $(\mathcal{R}_{\text{tr}},\mathcal{R}_{\text{te}})$}
  \State $\phi\gets$ pretrained weights; fine-tune 6 epochs on $\mathcal{R}_{\text{tr}}$ ($\lambda=0$, lr $5\cdot10^{-4}$)
  \State score $\mathcal{R}_{\text{te}}$ with $p^{\mathrm{post}}_t$; the top-ranked step(s) are the predicted error location(s)
\EndFor
\end{algorithmic}
\end{algorithm}

\subsection{Schema-agnostic encoding (Alg.~\ref{alg:abs})}
\model reads words, and a word it never saw in training is an unknown token. In a new domain most nouns, file names, tool names and entity names are new: on the held-out \emph{files} domain, 41\% of the tokens are unknown to a model trained on the other three domains. Alg.~\ref{alg:abs} removes that dependence. Tools are mapped to five roles (query, inspect, compute, commit, finish). Words shared by at least two training domains are kept, and every other word becomes a placeholder \texttt{<e$k$>}, numbered by first appearance within the trace. A per-trace hash offset shuffles the numbering, so the model cannot learn that the first entity is special. The same entity keeps the same placeholder throughout a trace, so a model can still tell whether the argument of an action is the entity named in the task, one seen in an earlier observation, or a new one. That relation, and not the entity itself, is what most reference errors violate. The provenance input is computed on the original words, so it is unaffected. With the encoding the unknown-token rate on \emph{files} falls to 12\%. The idea is delexicalisation~\cite{hermann2015reading,mrksic2017nbt} applied to agent traces. The encoded vocabulary is small (216 types), so the schema-agnostic model has 0.43M parameters.

\subsection{Conformal alarm threshold (Alg.~\ref{alg:conf})}
A deployed monitor needs one number, the alarm threshold $\theta$, and an operator needs to know how often it will interrupt a run that would have succeeded. Setting $\theta$ at the empirical $(1-\alpha)$ quantile of successful validation runs estimates that rate, but does not bound it. Alg.~\ref{alg:conf} uses split-conformal calibration~\cite{vovk2005alrw,angelopoulos2021gentle,bates2023outliers}. Let $s_i$ be the largest alarm score of the $i$-th of $n$ successful calibration runs. If $\theta$ is the $\lceil (n+1)(1-\alpha)\rceil$-th smallest $s_i$, a new successful run exchangeable with them alarms with probability at most $\alpha$. This bound holds on average over calibration sets. Choosing the order statistic from the Beta distribution of the coverage instead bounds the false-alarm rate by $\alpha$ with probability at least $1-\delta$ over the calibration draw. The calibration needs no step labels, only episodes known to have succeeded, which any deployment logs.

\subsection{Late fusion (Alg.~\ref{alg:fuse})}
\model and the Feature GBM reach the same AUROC (Section~\ref{sec:exp}) from different inputs: one learns from raw tokens, the other from 36 features engineered around the error taxonomy. Alg.~\ref{alg:fuse} stacks them~\cite{wolpert1992stacked}. A logistic regression on the two logits is fitted on validation steps, separately for the pre-execution and post-observation scores. It has three parameters, so it cannot overfit the 5{,}710 validation steps.

\subsection{Transfer to real traces (Alg.~\ref{alg:transfer})}
Real traces with step labels are scarce: Who\&When has 184 and TRAIL 148. Alg.~\ref{alg:transfer} converts a real trace into \model's format: each message or span is a step, its author is the tool, and its text, cut to a token budget so the whole trace fits the 1{,}024-token window, is the thought. The schema-agnostic encoding then maps the real text to the pretrained vocabulary without extending it. We compare three uses of the pretrained model: as is (zero-shot), fine-tuned per cross-validation fold, and the same architecture trained from scratch on the real folds. If pretraining on simulated errors transfers anything, fine-tuning should beat training from scratch.

\section{Experiments}\label{sec:exp}
\subsection{Setup}
All detectors are trained on the 8{,}400 training episodes, tuned on the 1{,}200 validation episodes and evaluated once on the 2{,}400 test episodes. Step-level metrics compare the 1{,}537 test error onsets with the 9{,}949 clean test steps; repeat steps of a loop after its onset are excluded, since flagging them is trivial once the loop has been caught. We report AUROC (with a 95\% episode-level bootstrap interval), AUPRC, and F1 at the threshold that maximises F1 on validation. \model results are the mean over 3 training seeds (seed spread in parentheses); bootstrap intervals and per-type results use seed~0. We ask five questions on \ds; Section~\ref{sec:real} turns to real agents.

\subsection{RQ1: Can a small model detect erroneous steps?}
Table~\ref{tab:main} answers yes. Before the action executes, \model reaches 0.975 AUROC and 0.914 AUPRC, against 0.727 for the hand-written rules and 0.952 for the n-gram model. It matches the feature-engineered GBM in AUROC (0.975; intervals overlap) and exceeds it in AUPRC (0.914 vs.\ 0.904) and F1 (0.849 vs.\ 0.831), through higher recall (0.756 vs.\ 0.714) at slightly lower precision. Seeing the observation adds about one AUROC point for every learned detector. That \model learns, from raw tokens and generic provenance tags, what the GBM was given through features designed with knowledge of the taxonomy is the main result; that neither reaches perfect recall shows the task is not trivial even on clean simulated data.

\textbf{Fusion.} \model and the GBM reach the same AUROC from different inputs, and their errors differ: stacking their logits (Alg.~\ref{alg:fuse}) lifts pre-execution AUROC to 0.982 (+0.007 over \model, 95\% CI [+0.005, +0.010]; +0.007 over the GBM) and post-observation AUROC to 0.990, with AUPRC 0.932 before execution. Both detectors receive substantial weight (logit coefficients 0.61, 0.85 for \model and the GBM), so neither subsumes the other. \textbf{Schema-agnostic encoding in domain.} Encoding traces schema-agnostically (Alg.~\ref{alg:abs}) costs some accuracy where the domains are known, because the model can no longer use tool names and domain vocabulary: 0.952 pre-execution AUROC against 0.975 for plain \model (means over 3 seeds), with 0.43M instead of 0.74M parameters.

\begin{table}[t]
\caption{Step-level error detection on the \ds test split (1{,}537 error onsets, 9{,}949 clean steps). Pre: scored before the action executes; post: after its observation. F1 and recall (R) at the validation-optimal threshold; best per column and mode in bold. \model: mean of 3 seeds (AUROC s.d.\ ${\le}$0.0012); interval from seed~0.}
\label{tab:main}
\centering\small
\setlength{\tabcolsep}{2.2pt}
\begin{tabular}{@{}llcccc@{}}
\toprule
Detector & & AUROC [95\% CI] & AUPRC & F1 & R \\
\midrule
Rules & pre & 0.727 [0.713, 0.741] & 0.387 & 0.441 & 0.321 \\
N-gram LR & pre & 0.952 [0.947, 0.957] & 0.844 & 0.743 & 0.677 \\
 & post & 0.955 [0.950, 0.960] & 0.850 & 0.756 & 0.653 \\
Feature GBM & pre & \textbf{0.975} [0.972, 0.978] & 0.904 & 0.831 & 0.714 \\
 & post & \textbf{0.984} [0.982, 0.986] & 0.932 & 0.851 & 0.759 \\
\model & pre & \textbf{0.975} [0.971, 0.978] & \textbf{0.914} & \textbf{0.849} & \textbf{0.756} \\
 & post & \textbf{0.984} [0.982, 0.987] & \textbf{0.940} & \textbf{0.876} & \textbf{0.804} \\
\midrule
Fusion (Alg.~\ref{alg:fuse}) & pre & \textbf{0.982} [0.980, 0.984] & 0.932 & 0.867 & 0.768 \\
 & post & \textbf{0.990} [0.989, 0.992] & 0.957 & 0.893 & 0.820 \\
\bottomrule
\end{tabular}
\end{table}

\subsection{RQ2: Which errors are hard?}
\begin{figure}[t]
\centering
\includegraphics[width=\columnwidth]{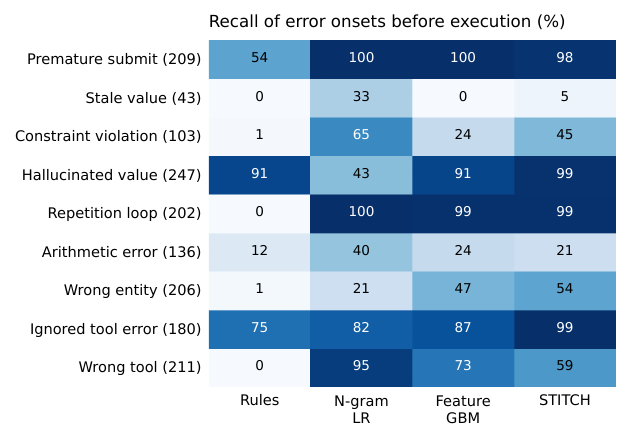}
\caption{Recall of test error onsets before execution, by error type (number of test onsets in brackets), at each detector's validation-optimal threshold. \model: seed~0.}
\label{fig:pertype}
\end{figure}

Fig.~\ref{fig:pertype} breaks recall down by type. Errors that leave a local trace are nearly solved by every learned detector: premature submission, repetition loops, ignored tool errors and hallucinated numbers (\model: 98--99\%). Errors that are only visible by \emph{reference} are hard: a wrong entity is a valid action on a real object (54\%), a constraint violation requires comparing a computed total with a budget stated in the task (45\%), an arithmetic error requires checking the arithmetic (21\%), and a stale value requires noticing that the agent used the first of two figures in an observation (5\%). The n-gram model's higher recall on constraint violations and wrong tools likely reflects lexical tells in the simulator's templates (a ``close enough'' thought before an over-budget purchase; a tool name that occurs only in erroneous calls), which real traces should not be expected to offer. These hard categories are the ones that, in the real-agent literature, account for silent failures~\cite{cemri2025mast,zhang2025whowhen}.

\subsection{RQ3: How early, and at what false-alarm cost?}
\begin{figure*}[t]
\centering
\includegraphics[width=0.95\textwidth]{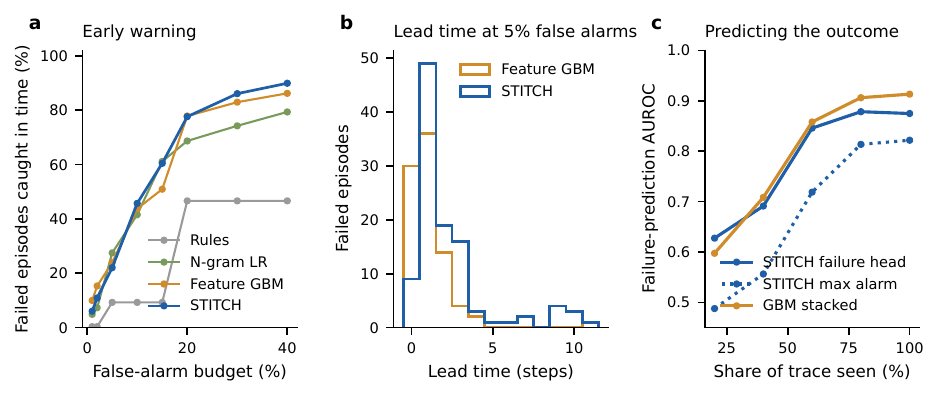}
\caption{Early warning on the \ds test split. (a) Share of failing episodes on which the alarm fires at or before the terminal step, as a function of the false-alarm budget (share of successful validation episodes that ever alarm). (b) Lead time of in-time alarms at a 5\% budget. (c) AUROC for predicting failure from the first 20--100\% of each trace; ``max alarm'' uses the running maximum of the step scores. \model curves in (a), (b): seed~0; failure head in (c): mean of seeds.}
\label{fig:early}
\end{figure*}

A deployed monitor is judged per episode: how many failing episodes it catches before they fail, at a tolerable rate of alarms on episodes that would have succeeded. Fig.~\ref{fig:early}a and Table~\ref{tab:early} show this trade-off. At a 10\% false-alarm budget \model catches 45\% of failing episodes before their terminal step (GBM 44\%, n-gram 42\%); at 20\% it catches about four in five. At a strict 5\% budget the learned detectors catch only 18--27\% (the rules 9\%). The reason is structural, and visible only because outcomes in \ds are emergent: a third of episodes with an error still succeed, and an alarm on such an episode counts as a false alarm for failure prediction even though it correctly flags an error. A step-error detector therefore spends much of its false-alarm budget on errors the agent would have recovered from.

When it does fire in time, \model fires early: at a 10\% budget 89\% of its in-time alarms come at least one step before the failing step (GBM 55\%), and at a 5\% budget the median lead is 4 steps (Fig.~\ref{fig:early}b). As a failure predictor, its dedicated failure head is better than the running maximum of its step scores at every prefix length (Fig.~\ref{fig:early}c): after 20\% of the trace it separates failing from succeeding episodes with 0.627 AUROC, after 60\% with 0.846. The stacked GBM, which sees the GBM step scores plus prefix statistics, is better late in the trace (0.913 vs.\ 0.875 on the full trace) but not early. With fused scores, 38\% of failing episodes are caught at a conformal 10\% budget.

\textbf{Calibrated alarms.} The thresholds above are empirical quantiles of successful validation episodes, so the false-alarm rate on new episodes is estimated, not guaranteed: in Table~\ref{tab:early} \model's realised test rate at a 5\% target is 5.7\%. Table~\ref{tab:conformal} checks the three rules of Alg.~\ref{alg:conf} by drawing 2{,}000 random calibration sets of the validation size from the pooled successful episodes and measuring the false-alarm rate on the rest. The plain quantile exceeds its target on average (5.08\% at $\alpha=5\%$ for \model). The conformal threshold keeps the mean at or below $\alpha$ for every detector and every $\alpha$, as theory says, but its realised rate still exceeds $\alpha$ in about half of the draws (47\%), because the guarantee holds on average over calibration sets. The training-conditional rule, with $\delta=0.1$, exceeds $\alpha$ in only 10\% of draws, at a cost in detection of 3.2 points at $\alpha=5\%$. Because calibration needs only episodes that are known to have succeeded, an operator can re-calibrate a deployed monitor from routine logs.

\begin{table}[t]
\caption{False-alarm control (Alg.~\ref{alg:conf}). 2{,}000 random calibration sets of 762 successful episodes each; FAR: realised false-alarm rate on the remaining successful episodes (mean, and share of draws with FAR${>}\alpha$). Caught: failing test episodes alarmed in time, threshold from the real validation set. PAC: training-conditional rule, $\delta=0.1$.}
\label{tab:conformal}
\centering\small
\setlength{\tabcolsep}{2.6pt}
\begin{tabular}{@{}llcccccc@{}}
\toprule
& & \multicolumn{3}{c}{$\alpha=5\%$} & \multicolumn{3}{c}{$\alpha=10\%$} \\
\cmidrule(lr){3-5}\cmidrule(lr){6-8}
Detector & Rule & FAR & ${>}\alpha$ & Caught & FAR & ${>}\alpha$ & Caught \\
\midrule
\model & quantile & 5.08 & 53 & 22.0 & 10.13 & 54 & 45.7 \\
 & conformal & \textbf{4.94} & 47 & 21.5 & \textbf{9.99} & 49 & 42.8 \\
 & PAC & \textbf{3.90} & 10 & 18.2 & \textbf{8.68} & 14 & 36.5 \\
\addlinespace[2pt]
Feature GBM & quantile & 5.09 & 55 & 23.9 & 10.11 & 52 & 43.7 \\
 & conformal & \textbf{4.92} & 48 & 22.5 & \textbf{9.93} & 48 & 42.6 \\
 & PAC & \textbf{3.90} & 9 & 16.9 & \textbf{8.61} & 14 & 40.4 \\
\addlinespace[2pt]
Fusion & quantile & 5.11 & 55 & 24.4 & 10.10 & 52 & 40.8 \\
 & conformal & \textbf{4.97} & 49 & 24.1 & \textbf{9.96} & 48 & 38.4 \\
 & PAC & \textbf{3.92} & 11 & 19.1 & \textbf{8.65} & 15 & 33.9 \\
\bottomrule
\end{tabular}
\end{table}

\begin{table}[t]
\caption{Early warning on test episodes. Threshold set so that the given share of successful \emph{validation} episodes alarm. Caught: failing episodes alarmed at or before their terminal step. Lead${\ge}1$: share of those alarms at least one step early. Ep.\ AUROC: maximum alarm level as a failure score.}
\label{tab:early}
\centering\small
\setlength{\tabcolsep}{3pt}
\begin{tabular}{@{}lcccc@{}}
\toprule
& \multicolumn{2}{c}{Caught (\%)} & Lead${\ge}1$ (\%) & Ep. \\
\cmidrule(lr){2-3}
Detector & @5\% & @10\% & @10\% & AUROC \\
\midrule
Rules & 9.3 & 9.3 & 82 & 0.657 \\
N-gram LR & 27.5 & 41.5 & 73 & 0.757 \\
Feature GBM & 23.9 & 43.7 & 55 & 0.806 \\
\model & 18.0 ($\pm$3) & 44.5 ($\pm$1) & 89 & 0.822 \\
\bottomrule
\end{tabular}
\end{table}

\subsection{RQ4: Does detection prevent failures?}
\begin{figure*}[t]
\centering
\includegraphics[width=0.85\textwidth]{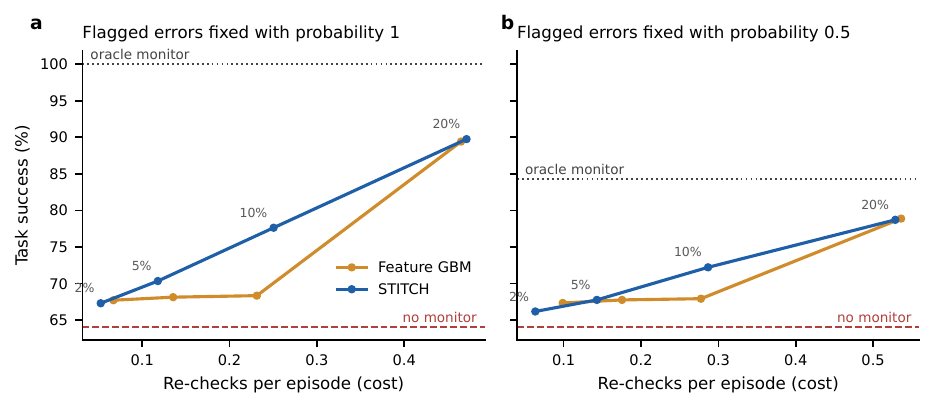}
\caption{Closed-loop intervention on the 2{,}400 test episodes. Each point is one false-alarm budget (2, 5, 10, 20\%; labels on the \model points); x: re-checks per episode; y: share of episodes that succeed. A flagged error is fixed with probability 1 (a) or 0.5 (b) and the episode re-simulated. Dashed: no monitor. Dotted: a monitor that flags exactly the labelled error steps.}
\label{fig:intervention}
\end{figure*}

Detection is only useful if acting on it helps. We close the loop in the simulator (protocol in Section~\ref{sec:exp}-\ref{sec:intervention}): when the alarm level before a step crosses the threshold, the agent re-checks that step. If the step is truly erroneous, the re-check fixes it with probability $q$; the corresponding injection is removed and the episode is re-simulated from the same seed, so everything downstream changes accordingly. A false alarm costs one re-check and changes nothing. At most three re-checks are allowed per episode. Fig.~\ref{fig:intervention} shows task success against the average number of re-checks per episode. Without a monitor, 64.1\% of test episodes succeed; a perfect monitor that flags exactly the labelled error steps reaches 100.0\% with $q=1$ and 84.2\% with $q=0.5$. With \model at a 10\% false-alarm budget, success rises to 77.6\% at 0.25 re-checks per episode; the GBM, at the same budget and cost, reaches only 68.3\%, because its first alarm lands on the erroneous step itself far less often: at this budget 97\% of \model's first alarms fall on an erroneous step, against 37\% of the GBM's, whose remaining alarms come at later steps, where a re-check can no longer undo the error. At a 20\% budget both reach about 90\% ($q=1$). With an unreliable re-check ($q=0.5$) the gains halve but remain: 72.2\% for \model at 10\%.

\subsection{RQ5: What does the detector rely on, and does it transfer?}
\begin{figure}[t]
\centering
\includegraphics[width=\columnwidth]{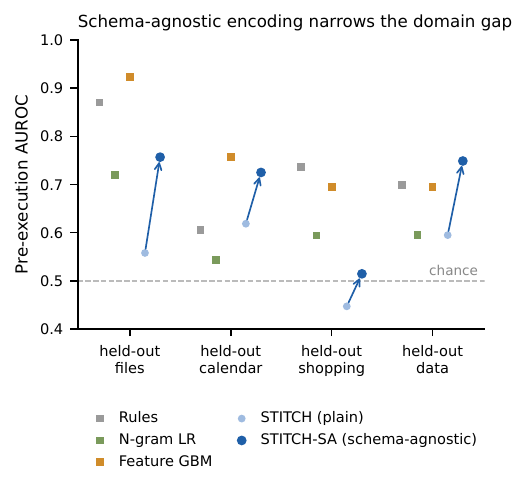}
\caption{Held-out-domain transfer (pre-execution AUROC; each detector trained on the other three domains). Arrows: from plain to schema-agnostic \model (Alg.~\ref{alg:abs}). Squares: detectors that do not learn from tokens.}
\label{fig:ood}
\end{figure}

\textbf{Ablations} (Table~\ref{tab:ablation}). Removing the provenance tags costs 3.4 AUROC points before execution and 9.1 points of failure-prediction AUROC, and drops \model below the n-gram baseline: much of the signal is \emph{where a word was seen before}. The loss is concentrated where theory says it should be: recall of hallucinated values falls from 99\% to 46\% and of wrong entities from 54\% to 26\% (seed~0). Removing observations costs 2.3 points; removing the agent's thoughts costs 3.0.
\textbf{Held-out domains} (Table~\ref{tab:ood}, Fig.~\ref{fig:ood}). Training on three domains and testing on the fourth exposes the main weakness of a detector that learns from raw tokens. Plain \model, which matched the GBM in domain, falls to 0.447--0.619 AUROC on held-out domains, below the hand-written rules on files. Its vocabulary misses 41\% of the tokens of held-out files traces: tool names, paths, entities and the domain's own phrasing all become one unknown symbol. The schema-agnostic encoding (Alg.~\ref{alg:abs}) addresses exactly this, and it helps on every held-out domain: 0.558 $\to$ 0.757 on files (95\% CI of the gain [+0.175, +0.223]); 0.619 $\to$ 0.725 on calendar (95\% CI of the gain [+0.063, +0.148]); 0.447 $\to$ 0.514 on shopping (95\% CI of the gain [+0.040, +0.096]); 0.595 $\to$ 0.749 on data (95\% CI of the gain [+0.114, +0.190]). Against the domain-agnostic GBM, the schema-agnostic \model it beats the GBM on data; remains below it on files, calendar, shopping (0.757 vs.\ 0.923, 0.725 vs.\ 0.758, 0.514 vs.\ 0.696). On shopping the five hand-written rules, which use no domain vocabulary at all, are the best held-out detector (0.737), a reminder of how much of in-domain AUROC is vocabulary. Delexicalising traces is thus most of the way to a transferable learned monitor, but not all of it: features designed to be domain-agnostic remain the safer choice when the monitor must watch tools it has never seen.

\textbf{Size and data} (Table~\ref{tab:scaling}). The detector is small already: at width 64 (0.30M parameters) it loses almost nothing (0.974 vs.\ 0.975 AUROC), and at width 32 (0.14M) it still reaches 0.959. It is more sensitive to data: with half the training episodes it reaches 0.964, with a quarter 0.902. Parameter counts differ slightly between data fractions because the vocabulary is built from the training split.

\begin{table}[t]
\caption{Ablations of \model (test AUROC, seed 0 except the full model, which is the seed mean).}
\label{tab:ablation}
\centering\small
\begin{tabular}{@{}lccc@{}}
\toprule
Variant & Pre & Post & Failure (full trace) \\
\midrule
\model (full) & 0.975 & 0.984 & 0.875 \\
without provenance tags & 0.941 & 0.948 & 0.784 \\
without thoughts & 0.944 & 0.968 & 0.878 \\
without observations & 0.952 & 0.952 & 0.775 \\
\bottomrule
\end{tabular}
\end{table}

\begin{table}[t]
\caption{Held-out-domain transfer: pre-execution AUROC on one domain's test episodes when that domain was excluded from training. In brackets: trained on all four domains. \model-SA: schema-agnostic encoding (Alg.~\ref{alg:abs}). Best held-out value per domain in bold.}
\label{tab:ood}
\centering\footnotesize
\setlength{\tabcolsep}{1.8pt}
\begin{tabular}{@{}lcccc@{}}
\toprule
Detector & Files & Calendar & Shopping & Data \\
\midrule
Rules & 0.870 & 0.605 & \textbf{0.737} & 0.700 \\
N-gram LR & 0.719 (0.975) & 0.544 (0.911) & 0.594 (0.931) & 0.594 (0.963) \\
Feature GBM & \textbf{0.923} (0.990) & \textbf{0.758} (0.933) & 0.696 (0.957) & 0.695 (0.985) \\
\model & 0.558 (0.991) & 0.619 (0.941) & 0.447 (0.950) & 0.595 (0.987) \\
\model-SA & 0.757 (0.988) & 0.725 (0.939) & 0.514 (0.926) & \textbf{0.749} (0.940) \\
\bottomrule
\end{tabular}
\end{table}

\begin{table}[t]
\caption{Model width and training-set size (pre-execution test AUROC, seed 0; training time on one CPU core).}
\label{tab:scaling}
\centering\small
\begin{tabular}{@{}lccc@{}}
\toprule
Configuration & Parameters & AUROC & Train time \\
\midrule
width 32 & 0.14M & 0.959 & 16 min \\
width 64 & 0.30M & 0.974 & 17 min \\
width 128 & 0.74M & 0.975 & 22 min \\
25\% of training data & 0.57M & 0.902 & 7 min \\
50\% of training data & 0.65M & 0.964 & 12 min \\
100\% of training data & 0.74M & 0.975 & 22 min \\
\bottomrule
\end{tabular}
\end{table}

\subsection{Intervention protocol}\label{sec:intervention}
For reproducibility we state the protocol of RQ4 precisely. Thresholds are set on validation episodes as in RQ3. For each test episode the monitor computes the alarm level $A_t$ from the current trace; at the first $t$ with $A_t>\theta$ the step is re-checked. If $y_t=1$, with probability $q$ the injection that caused it is removed and the episode is regenerated from its seed with the remaining injections; the monitor then resumes from step $t$ of the new trace, with its running maximum reset. If $y_t=0$ the monitor resumes at $t+1$. The reported cost is the number of re-checks; the length of the regenerated episode is not counted. The oracle monitor alarms exactly at labelled error steps.

\section{Real Agent Failures: Who\&When and TRAIL}\label{sec:real}
\ds is simulated, so the question that matters most is whether what it teaches carries over to real agents. We use two public benchmarks with human step labels. \emph{Who\&When}~\cite{zhang2025whowhen} contains 184 failed multi-agent logs: 126 from algorithm-generated CaptainAgent teams and 58 from hand-crafted Magentic-One runs on GAIA and AssistantBench. Each is annotated with the agent responsible for the failure and the decisive error step. \emph{TRAIL}~\cite{deshpande2025trail} contains OpenTelemetry traces of smolagents runs on GAIA and SWE-bench Lite, with every error annotated by span, one of 21 categories and an impact level. One of its annotation files are not valid JSON and are skipped by the official scorer; we skip the same ones, leaving 147 traces.

\textbf{Protocol.} Both benchmarks are small, so every detector is trained and tested by 3$\times$5-fold cross-validation over traces: grouped by question for Who\&When, so that the same task never appears in both training and test folds, and stratified by source for TRAIL. All detectors see identical folds. A trace is read as a sequence of steps (messages, or LLM-call and tool spans), and a detector scores every step. On Who\&When, the top-scoring step is the predicted decisive step and its author the predicted agent. On TRAIL, the $k$ top-scoring steps are the predicted error locations, with $k$ proportional to trace length at the rate observed in the training folds; a category classifier (logistic regression on TF--IDF and step features) then labels each predicted location. We fix $k$ because TRAIL's official location accuracy is recall only: flagging every span scores 0.97 at a precision of 0.26 (Table~\ref{tab:trail}). We therefore also report location precision. We score with the official metrics: step and agent accuracy for Who\&When; location accuracy, joint location--category accuracy and weighted category F1 for TRAIL. The detectors are the feature and n-gram models of Section~\ref{sec:model}, re-built on each benchmark's step texts; a position-only GBM; and \model transferred by Alg.~\ref{alg:transfer}: zero-shot, fine-tuned, or trained from scratch on the same folds.

\textbf{Comparison with published results.} The published numbers come from LLM judges used zero-shot, and from AgenTracer-8B, which was trained on thousands of separate, automatically annotated failures. Our detectors are trained on the benchmark's own folds. The comparison is therefore not like for like: it shows what a few dozen labelled traces and a model of at most a few million parameters can do, beside what frontier models do without them. We take every published number from the setting in which the judge does not see the task's ground-truth answer, since none of our detectors does.

\begin{table*}[t]
\centering
\caption{Failure attribution on Who\&When (accuracy, \%). Published rows are zero-shot LLM judges, or AgenTracer-8B trained on separate data, without access to the ground-truth answer. Our rows are trained by 3$\times$5-fold cross-validation over traces grouped by question (mean over repeats; the largest standard deviation over repeats is 4.5 points). AG: algorithm-generated subset (126 logs); HC: hand-crafted subset (58 logs). Best in each column in bold.}
\label{tab:whowhen}
\footnotesize
\begin{tabular}{llcccccc}
\toprule
& Method (backbone) & Step AG & Step HC & Step$\pm$3 HC & Agent AG & Agent HC & Params \\
\midrule
Published & Random~\cite{zhang2025whowhen} & 19.1 & 4.2 & -- & 29.1 & 12.0 &  \\
 & All-at-once~\cite{zhang2025whowhen} (GPT-4o) & 13.5 & 3.5 & -- & 51.1 & 53.4 & -- \\
 & Step-by-step~\cite{zhang2025whowhen} (GPT-4o) & 15.3 & 8.8 & -- & 26.0 & 32.8 & -- \\
 & Binary search~\cite{zhang2025whowhen} (GPT-4o) & 16.6 & 6.9 & -- & 30.1 & 36.2 & -- \\
 & LLM judge~\cite{zhang2026agentracer} (DeepSeek-R1) & 29.5 & 6.9 & -- & \textbf{65.1} & 53.4 & 671B \\
 & LLM judge~\cite{zhang2026agentracer} (Claude-Sonnet-4) & 38.8 & 19.0 & -- & 51.1 & 50.0 & -- \\
 & AgenTracer~\cite{zhang2026agentracer} (Qwen3-8B, RL) & 37.3 & \textbf{20.7} & -- & 63.7 & \textbf{63.8} & 8B \\
\midrule
Ours (trained, CV) & Random, expected & 12.0 & 4.2 & -- & 33.2 & 12.4 &  \\
 & Position-only GBM & 21.2 & 10.9 & 28.2 & 37.3 & 33.3 & 200 trees \\
 & Feature GBM & 38.4 & 14.4 & 21.8 & 56.6 & 49.4 & 200 trees \\
 & N-gram + features LR & \textbf{39.9} & \textbf{20.7} & 29.9 & 56.6 & 50.6 & $\le$50k \\
 & \model, zero-shot & 12.7 & 0.0 & 6.9 & 45.2 & 0.0 & 0.43M \\
 & \model, from scratch & 19.8 & 4.6 & 25.3 & 38.4 & 9.2 & 0.43M \\
 & \model, pretrained + fine-tuned & 13.8 & 1.7 & 28.7 & 42.9 & 5.2 & 0.43M \\
 & \model + LR (rank fusion) & 37.0 & 12.6 & 24.7 & 60.8 & 40.2 &  \\
\bottomrule
\end{tabular}
\end{table*}

\begin{table*}[t]
\centering
\caption{Error localisation and categorisation on TRAIL, official metrics. Published rows are zero-shot long-context LLMs, averaged over three runs; CLE means the trace did not fit in the model's context. Our rows are trained by 3$\times$5-fold cross-validation (mean over repeats) and predict about as many locations per trace as annotators marked ($\bar k$). \emph{Flag every step} shows that location accuracy alone rewards flagging everything; location precision is the share of predicted locations that are annotated errors. Best in each column among methods that predict a limited number of locations in bold.}
\label{tab:trail}
\footnotesize
\setlength{\tabcolsep}{3.6pt}
\begin{tabular}{llccccccccc}
\toprule
& & \multicolumn{4}{c}{GAIA (116 traces)} & \multicolumn{4}{c}{SWE-bench Lite (31 traces)} & \\
\cmidrule(lr){3-6}\cmidrule(lr){7-10}
& Method & Cat.\ F1 & Loc.\ acc. & Joint & Loc.\ prec. & Cat.\ F1 & Loc.\ acc. & Joint & Loc.\ prec. & $\bar k$ \\
\midrule
Published & Gemini-2.5-Pro~\cite{deshpande2025trail} & \textbf{0.389} & \textbf{0.546} & 0.183 & -- & 0.148 & 0.238 & 0.050 & -- & -- \\
 & Gemini-2.5-Flash~\cite{deshpande2025trail} & 0.337 & 0.372 & 0.100 & -- & 0.213 & 0.060 & 0.000 & -- & -- \\
 & OpenAI o3~\cite{deshpande2025trail} & 0.296 & 0.535 & 0.092 & -- & \multicolumn{4}{c}{CLE} & -- \\
 & Claude-3.7-Sonnet~\cite{deshpande2025trail} & 0.254 & 0.204 & 0.047 & -- & \multicolumn{4}{c}{CLE} & -- \\
 & GPT-4.1~\cite{deshpande2025trail} & 0.218 & 0.107 & 0.028 & -- & 0.166 & 0.000 & 0.000 & -- & -- \\
 & Llama-4-Maverick~\cite{deshpande2025trail} & 0.122 & 0.023 & 0.000 & -- & 0.191 & 0.083 & 0.000 & -- & -- \\
\midrule
Ours (trained, CV) & Random $k$ steps & 0.316 & 0.197 & 0.074 & 0.248 & 0.399 & 0.214 & 0.109 & 0.428 & 3.9 \\
 & Flag every step & 0.445 & 0.974 & 0.394 & 0.257 & 0.571 & 0.961 & 0.505 & 0.418 & 17.8 \\
 & Position-only GBM & 0.323 & 0.407 & 0.148 & 0.532 & 0.472 & 0.238 & 0.115 & 0.482 & 3.9 \\
 & Feature GBM & 0.341 & 0.520 & \textbf{0.211} & \textbf{0.624} & \textbf{0.487} & \textbf{0.264} & \textbf{0.164} & \textbf{0.553} & 3.9 \\
 & N-gram + features LR & 0.313 & 0.506 & 0.194 & 0.610 & 0.374 & 0.259 & 0.135 & 0.506 & 3.9 \\
 & \model, zero-shot & 0.269 & 0.075 & 0.038 & 0.078 & 0.396 & 0.176 & 0.093 & 0.319 & 3.9 \\
 & \model, from scratch & 0.343 & 0.336 & 0.125 & 0.440 & 0.380 & 0.233 & 0.114 & 0.481 & 3.9 \\
 & \model, pretrained + fine-tuned & 0.312 & 0.234 & 0.077 & 0.317 & 0.354 & 0.234 & 0.111 & 0.462 & 3.9 \\
\bottomrule
\end{tabular}
\end{table*}

\begin{figure*}[t]
\centering
\includegraphics[width=\textwidth]{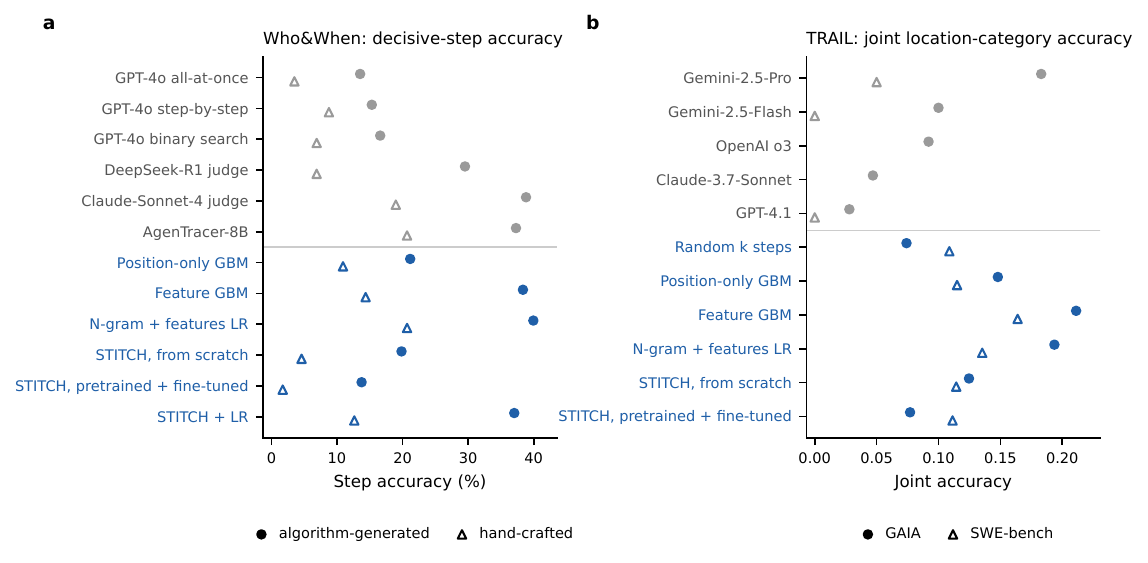}
\caption{Real agent failures. (a) Who\&When: share of failed logs in which the top-scoring step is the annotated decisive step. (b) TRAIL: joint location--category accuracy. Grey: published results (zero-shot LLM judges; AgenTracer-8B trained on separate data), without the ground-truth answer. Blue: our detectors, trained by 3$\times$5-fold cross-validation on the benchmark. Circles and triangles: the two parts of each benchmark.}
\label{fig:real}
\end{figure*}

\subsection{Who\&When}
Table~\ref{tab:whowhen} and Fig.~\ref{fig:real}a give the results. Trained on four fifths of the benchmark, small detectors localise the decisive step far more often than the zero-shot GPT-4o methods of~\cite{zhang2025whowhen}: the n-gram logistic regression reaches 39.9\% on algorithm-generated logs against at most 16.6\% for GPT-4o, and the n-gram logistic regression reaches 20.7\% on the long hand-crafted logs against at most 8.8\%. Against the strongest published systems---a Claude-Sonnet-4 judge (38.8\% and 19.0\%) and AgenTracer-8B (37.3\% and 20.7\%), an 8B model trained with reinforcement learning on separate failure data---our best step accuracy (39.9\% and 20.7\%) is level with theirs on algorithm-generated logs and level with theirs on hand-crafted logs, within two standard deviations over repeats counting as level, with models four to five orders of magnitude smaller. Agent-level accuracy tells a different story: naming the responsible agent is where the large judges are strongest (up to 65.1\% and 63.8\%), and our detectors, which pick the agent of the top-scoring step, reach 56.6\% and 50.6\%. Position alone is a strong cue: the position-only GBM localises 21.2\% and 10.9\% of decisive steps, which says that much of the attainable step-level signal on this benchmark is structural, and that position should be a standard baseline for failure attribution.

\subsection{TRAIL}
Table~\ref{tab:trail} and Fig.~\ref{fig:real}b give the results. On the 116 GAIA traces, trained detectors that predict about as many locations as annotators marked (on average 4.0 per trace) are competitive with the strongest long-context LLM. The feature gbm locates 0.520 of the annotated error spans, against 0.546 for Gemini-2.5-Pro and 0.535 for o3, and the Feature GBM reaches a joint location--category accuracy of 0.211, against 0.183; 62\% of its predicted locations are annotated errors. Category F1 is the exception: the best trained detector reaches 0.343 against 0.389 for Gemini-2.5-Pro, because a classifier trained on about a hundred traces cannot match an LLM's reading of what went wrong. The SWE-bench part is too small to rank methods: its 31 traces have dense errors, and random choice of $k$ steps already reaches location accuracy 0.214 and joint accuracy 0.109, comparable to every trained detector (0.111--0.164) and above every published LLM (at most 0.050). Finally, flagging every step reaches location accuracy 0.97 on GAIA at a precision of 0.26; any method that outputs many locations will look good on location accuracy alone, and we recommend that TRAIL results report the number of predicted locations and their precision.

\subsection{What transfers from simulation}
The three uses of \model separate what the simulator teaches from what the real folds teach. Used zero-shot, the \ds model localises 12.7\% and 0.0\% of Who\&When decisive steps and reaches a TRAIL GAIA joint accuracy of 0.038, at or below the random level (12.0\% and 4.2\%; 0.074). Fine-tuning the pretrained model reaches 13.8\% and 1.7\% on Who\&When and 0.077 on TRAIL, against 19.8\%, 4.6\% and 0.125 for the same architecture trained from scratch: pretraining on simulated errors does not help (-6.1 and -2.9 points on Who\&When, -0.048 joint accuracy on TRAIL). On both benchmarks, however, the transferred transformer does not beat the feature and n-gram models trained on the same folds (39.9\% on algorithm-generated Who\&When logs; 0.211 on TRAIL GAIA). With a hundred-odd real traces, a model of hand-built step features remains the stronger choice; what the simulator offers is a starting point for a learned monitor, not a substitute for real labels.

\section{Discussion}
\textbf{Errors are not failures.} The most consequential design choice in \ds is that outcomes are emergent. It exposes a tension that failure-only benchmarks such as Who\&When cannot show. A detector that is excellent at flagging erroneous steps (0.975 AUROC before execution) still catches only about a fifth of failing episodes at a 5\% false-alarm budget. A third of erroneous episodes recover, and every alarm on them interrupts, from the user's point of view, a run that would have succeeded. A monitor should therefore be judged by the episode-level trade-off of Fig.~\ref{fig:early}a and by what an intervention achieves (Fig.~\ref{fig:intervention}), not by step-level AUROC alone. Because that trade-off is set by one threshold, calibrating it conformally (Alg.~\ref{alg:conf}) is the cheapest way to make a monitor's cost predictable.

\textbf{Small and trained versus large and zero-shot.} On both real benchmarks, models with at most a few million parameters, trained on a few dozen labelled traces, localise errors as well as or better than frontier LLM judges used zero-shot. They also reach the step accuracy of AgenTracer-8B, whose training used thousands of separately annotated failures. This should not be read as ``small beats large''. Our detectors were trained on each benchmark's own distribution, and the LLMs were not. The LLMs remain clearly better at the parts of attribution that need understanding rather than pattern: naming the responsible agent, and the category of a TRAIL error. Two practical conclusions follow. A cheap trained localiser, together with a position-only baseline, is a baseline that failure-attribution work should report. And a sensible system pairs the two: a small monitor that runs at every step and decides \emph{where} to look, and a large model, called rarely, that explains \emph{what} went wrong.

\textbf{What the simulator does and does not give.} \ds makes it possible to measure what real data cannot: pre-execution detection with known consequences, false alarms on successful runs, and the effect of intervening. What it does not give is a monitor that works on real traces out of the box. Zero-shot transfer is weak, and on real traces the transformer pretrained on \ds is no better than feature models trained on the same few traces (Section~\ref{sec:real}). We see the simulator as a laboratory for monitoring methods---alarm calibration, intervention policies, early-warning metrics---rather than as a source of training data for deployment.

\textbf{Transfer.} A monitor that learns from tokens learns the tools it was trained on. The schema-agnostic encoding removes much of that dependence by delexicalising traces, and on every held-out domain it lifts \model well above its plain version. Features designed to describe relations (``this number has not been seen before'', ``this step repeats the last one'') rather than words remain more robust on the domain whose surface differs most. Fusing the two kinds of detector is the best of both in domain. Its value out of domain is an open question that our held-out experiments, with one seed per run, cannot settle.

\textbf{What remains hard.} The errors that every detector misses---wrong entities, constraint violations, arithmetic and stale values---are those that require relating an argument to a specific earlier fact, or re-doing a computation. Provenance and placeholders help with the former. The latter suggests giving the monitor tools of its own (a calculator, a constraint checker), in the spirit of CRITIC~\cite{gou2024critic}.

\textbf{Limitations.}
(i)~\ds is simulated. Thoughts and observations come from a few templates per step, so a learned detector can exploit surface regularities that real traces lack. Numbers on \ds measure what is learnable with clean labels, not performance on deployed agents.
(ii)~Recovery probabilities, error rates and the error mixture are design choices, not estimates from real agents, and they set the base rates behind every episode-level number.
(iii)~The real benchmarks are small (184 and 147 traces), contain only failures (Who\&When) or few successes, and come from a handful of agent frameworks. We could not measure false alarms on real successful runs, and the SWE-bench part of TRAIL is too small to rank methods.
(iv)~We ran no LLM judge ourselves, because no model API was available in our environment. Published numbers are quoted under their authors' protocols, which differ from ours: they were zero-shot or trained on other data, and ours are cross-validated.
(v)~Held-out-domain and transfer results use one training seed per configuration. The in-domain models use three, and their seed variation in AUROC is small.
(vi)~Real traces are cut to fit \model's 1{,}024-token window. No decisive Who\&When step is cut off, but the tails of three TRAIL traces are.

\section{Conclusion}
We asked whether a small model can spot an agent's mistakes in its own trace before they cause failure. On \ds, a 0.74M-parameter transformer flags erroneous actions before they execute with 0.975 AUROC, 0.982 when fused with a feature model, and, acting on its alarms in closed loop, raises task success from 64.1\% to 77.6\%. A schema-agnostic encoding narrows, but does not close, the gap to unseen tools; a conformal threshold turns the false-alarm budget into a guarantee that needs only successful runs to calibrate. On the real failures of Who\&When and TRAIL, detectors trained on a few dozen labelled traces localise errors as well as or better than published LLM judges, at a tiny fraction of their size, while LLMs remain better at saying who failed and why; a transformer pretrained on simulated errors does not carry that skill over. The open problems are those our results expose: transfer to unseen tools, errors that can only be found by checking an argument against an earlier fact, and the gap between detecting an error and preventing a failure.

\section*{Reproducibility}
All results are produced from fixed seeds by nine scripts: data generation, baselines, \model training, Who\&When, intervention, tables and figures, TRAIL, v2 analyses and v2 figures. The dataset is regenerated bit-for-bit by the simulator. Who\&When and TRAIL are downloaded from their public repositories; TRAIL is not redistributed, at its owners' request. Training used CPU only (two cores, PyTorch~2.15, scikit-learn~1.9).

\bibliographystyle{IEEEtran}
\bibliography{refs}

\end{document}